\documentclass[letterpaper]{article}

\usepackage{aaai2027}
\usepackage[hyphens]{url}
\usepackage{graphicx}
\usepackage{natbib}
\usepackage{caption}
\usepackage{amsmath}
\usepackage{amssymb}

\usepackage{listings}
\usepackage{multirow}
\usepackage{booktabs}
\usepackage{tabularx}
\usepackage{array}
\usepackage{subcaption}

\lstdefinestyle{promptstyle}{
    basicstyle=\footnotesize\ttfamily,
    numbers=left,
    numberstyle=\footnotesize,
    numbersep=12pt,
    aboveskip=0pt,
    belowskip=0pt,
    breaklines=true,
    showstringspaces=false,
    tabsize=2,
    xleftmargin=2em,
    columns=fullflexible
}

\newcommand{\methodname}{\textsc{CGCP}}
\newcommand{\partnerorg}{Digital Green}
\newcommand{\appname}{FarmerChat}

\title{Context-Guided Churn Prediction: Explainable Farmer Engagement in Agricultural Chatbots}

\author{
Yuchen Dou\textsuperscript{\rm 1},
Modhumonty Das\textsuperscript{\rm 1},
Jona Repishti\textsuperscript{\rm 2},\\
Xiang Lorraine Li\textsuperscript{\rm 1},
Fei Fang\textsuperscript{\rm 3},
Zheyuan Ryan Shi\textsuperscript{\rm 1}
}
\affiliations{
\textsuperscript{\rm 1}University of Pittsburgh,
\textsuperscript{\rm 2}Digital Green,
\textsuperscript{\rm 3}Carnegie Mellon University,
\\
yud105@pitt.edu, ryanshi@pitt.edu
}

\begin{document}
\maketitle
\begin{abstract}
LLM-powered chatbots are increasingly critical for smallholder farmers, yet face severe user churn limiting their long-term impact. In collaboration with \partnerorg{}, whose \appname{} serves over 830,000 farmers, we address churn prediction in a domain with sparse histories, task-oriented dialogue, and limited digital literacy. We introduce Context-Guided Churn Prediction (\methodname), a hybrid framework fusing behavioral analytics with LLM-instructed signals that significantly outperforms strong baselines. We further conduct a pilot evaluation with diverse stakeholders using interpretable explanations, reporting quantitative and qualitative findings. \methodname{} is projected to retain 14,200 additional farmers or prevent 50,000 false positive alerts annually.

\end{abstract}

\section{Introduction and Related Work}

Smallholder farmers provide for millions of livelihoods worldwide~\cite{mgbenka2016review}, 
but the lack of timely and reliable agronomic advice renders them vulnerable to climate change and market fluctuations~\cite{ndimbwa2021channels, mapiye2023information}.
Governments have established agricultural extension systems to disseminate advisory recommendations. 
In India, there are 550,000 extension agents who advise 200 million farmers. 
These programs are too big to maintain a proper level of training for agents,
while too small to ensure all farmers receive adequate guidance.

\begin{figure}[t]
  \centering
  \includegraphics[width=0.95\columnwidth]{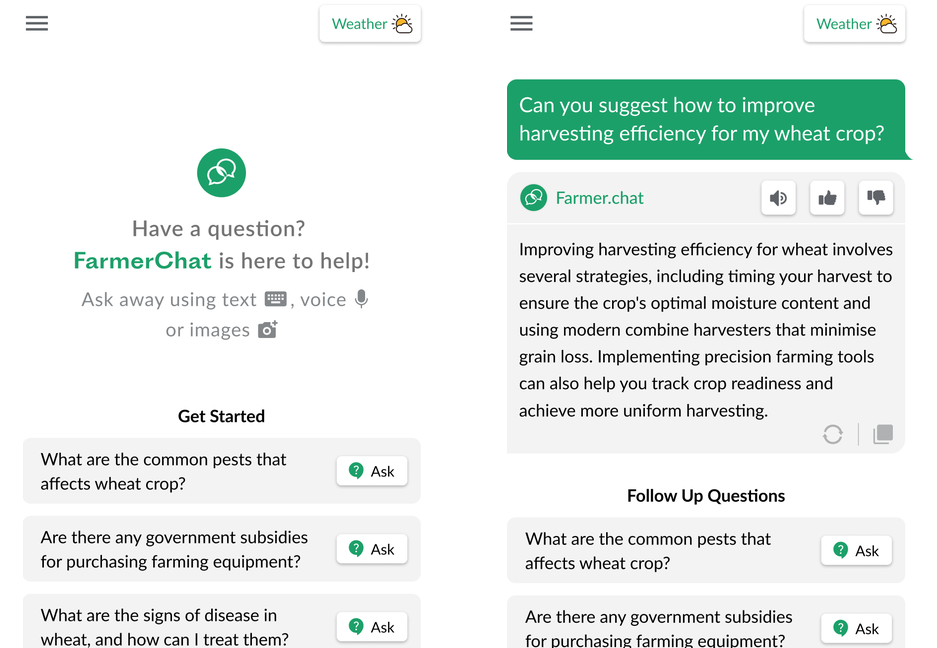}
  \caption{On the \appname{} app, farmers may ask any questions. The chatbot would reply to the query.}
  \label{fig:screenshot}
\end{figure}

Large language models (LLMs) offer a promising path to bridge this gap by delivering agricultural recommendations \cite{sapkota2025multi, tzachor2023large}. 
Recently, many organizations have developed 
LLM-powered chatbots that enable farmers to receive guidance (e.g. Figure~\ref{fig:screenshot})~\cite{mastel2025mbaza, ramjee2025ashabot}.

Despite this early success, such platforms face substantial user churn: a large fraction of farmers stop returning after only a few interactions. 
We partner with \partnerorg{}, a nonprofit organization that has been working with agriculture extension systems since 2008.
Their \appname{} chatbot has reached over 830,000 farmers across Africa, India, and South America.
However, even with this arguably most successful product in this vertical, 1-day retention has been about only 16\%, and 30-day retention has been only about 5\%. 
High churn increases the cost of farmer outreach, which often requires in-person field staff, and represents a missed opportunity for farmers who could benefit from continuous support. Identifying users at risk of disengagement is thus critical~\cite{tsai2009customer, verbeke2011building}.

However, predicting churn in general remains challenging \cite{de2022predicting}. 
Traditionally, research mainly focuses on user behavior and user network data \cite{bin2007customer, brandusoiu2013churn, adwan2014predicting, mishra2017novel}. 
LLMs enabled more effective processing of textual data with richer semantic information, and have been applied to the adjacent task of user satisfaction estimation~\cite{lin2024interpretable, wang2024interpretable, kim2025llm}; however, churn prediction is noisier and spans a longer horizon, making LLM-only approaches insufficient.
Generic churn prediction focuses on sentiment analysis or embedding spaces~\cite{li2019efficient, xie2009customer}.
However, in digital agriculture, the task-oriented nature of agricultural queries makes conversations between returning and churning users linguistically similar and often sentiment-neutral.
Farmers' engagement patterns are also by environmental cycles and offline dynamics, complicating the prediction task.

Centering our study around this challenge, we make two contributions.
First, we propose Context-Guided Churn Prediction (\methodname), a novel hybrid framework that integrates behavioral features with LLM-instructed signals: it first utilizes a lightweight neural network to capture demographic and engagement trends, and then selectively activates an LLM to analyze conversation history only when behavioral signals are ambiguous, achieving significant improvement over strong baselines.
Second, we bridge the gap between model performance and operational utility through a controlled pilot evaluation with \partnerorg{} stakeholders, developing interpretability methods that translate predictions into actionable insights and evaluating them with staff in various roles; the study confirms the need for interpretability within churn predictions and highlights how such explanations could go wrong in practice.

\section{Context-Guided Churn Prediction}
\label{sec:section_dataset}

\subsection{\appname{} Dataset}

\appname{} is a task-oriented chatbot specializing in addressing agriculture-related questions. Farmers can interact with the chatbot by uploading their inquiries in the form of pictures, voice and texts as shown in Figure~\ref{fig:screenshot}. After receiving those inquiries, the chatbot will provide a response based on its agricultural knowledge.

We obtained a subset of the \appname{} data from 2024 to early 2025 through our partner \partnerorg{}.
The dataset contains 140562 question-answer pairs between the user and the chatbot, with countrywise breakdown in the \appname{} Dataset subsection of the supplementary appendix. Each record contains the messages, the timestamp, and the anonymized user ID.
The dataset also contains basic demographic information, such as gender, age, and onboarding date, as well as agriculture-related household information. All personally identifiable information has been removed.

\textbf{ We define churning as whether a user returns to the chatbot again within a given time window after their most recent interaction on the platform.} Churn rate is the percentage of user sessions where the user does not return within the given time window.
About $60\%$ of the users do not return to the chatbot within the first week after their last session, and about $50\%$ never return within four weeks. This has caused significant operational challenges at \partnerorg{}, and also represents missed opportunities for farmers.
Identifying potential churners would help with in-app and on-the-ground outreach efforts.

Many factors could affect user churn.
Across all churn windows, new users, who just had their first interaction, account for more churning cases compared to returning users.
However, some intuitive factors turn out to be not as helpful, and we visualize them in the \appname{} Dataset subsection of the supplementary appendix. User feedback is extremely sparse ($\sim$2\%) and noisy, while embeddings, sentiment, and response quality show no obvious distinction between churning and non-churning users (see Response Quality in the supplementary appendix), indicating the inherent difficulty of churn prediction on a task-oriented chatbot. Topics and patterns in chat history are still informative: users expressing interest in time-sensitive topics or complex long-term problems are more likely to return, which motivates the LLM feature design in the following sections.

\subsection{Tabular Feature and Labeling}
On \appname{}, a conversation \(C_{u,d}\) is a set of QA pairs between user \(u \in \mathcal{U}\) and the chatbot on day \(d \in \mathcal{D}\). Engagement features \(\mathbf{E}_{u,d}\) track behavioral signals such as past interaction count \(\mathrm{Past}^{(\Delta)}_{u,d} = \sum_{d'=d-\Delta}^{d-1} I_{u,d'}\), where \(\Delta\) is the context window and \(I_{u,d}\) indicates whether \(u\) interacted on day \(d\); demographic features \(\mathbf{D}_u\) include age, gender, and region. Each instance is \(x_{u,d} = (\mathbf{E}_{u,d}, \mathbf{D}_u, C_{u,d})\). The label \(y_{u,d} = 1\) if user \(u\) is absent for all of \(\{d+1,\dots,d+w\}\) after interacting on day \(d\) (and 0 otherwise), using a \(w=7\)-day window aligned with weekly agricultural monitoring.

\subsection{LLM Feature Generation}
\label{sec:llmfeatures}
The weak signal in embeddings, sentiment, and response quality reflects the intrinsic difficulty of churn prediction for task-oriented platforms like \appname{}. Moreover, users of \appname{} primarily come from rural regions in India and Africa. Many users express themselves through a small number of loosely connected words, which makes extracting patterns or user sentiments substantially difficult. Thus, as topic signals are generally easier to infer and more robust to noisy language use, we design two types of LLM features: pattern features and topic features, which capture user interests and behavior tendencies. Examples of LLM-instructed features are shown in LLM-Instructed Features in the supplementary appendix.

We define stay-related patterns \(\mathcal{P}^{\text{stay}}\), churn-related patterns \(\mathcal{P}^{\text{churn}}\), and stay-related topic features \(\mathcal{T}^{\text{stay}}\) as sets of short natural language descriptions. Pattern features capture conversational behaviors: a user who revisits a topic across their current and recent past conversations \(H_{u,d} = (C_{u,a} \mid d{-}c \le a < d)\) (context window \(c=3\)) signals continued engagement; unfocused queries signal churn risk. Topic features are natural language phrases covering time-sensitive topics (e.g., rain estimation) and complex ongoing problems (e.g., pest control, fertilizer planning) that prompt return visits, constructed with domain knowledge support from \partnerorg{} staff.

We leverage an LLM (see Prompt: Detecting Signals with an LLM in the supplementary appendix) to extract signals \(\mathcal{P}^{\text{stay}}\), \(\mathcal{P}^{\text{churn}}\) and \(\mathcal{T}^{\text{stay}}\) from conversations via a binary detection function \(g_{\phi} : \mathcal{C} \times \mathcal{S} \to \{0,1\}\), where \(g_{\phi}(c, \mathcal{S}) = 1\) iff any signal \(s \in \mathcal{S}\) is detected in conversation \(c\).

\subsection{Model Structure}

\begin{figure}[t]
  \centering
  \includegraphics[width=\columnwidth]{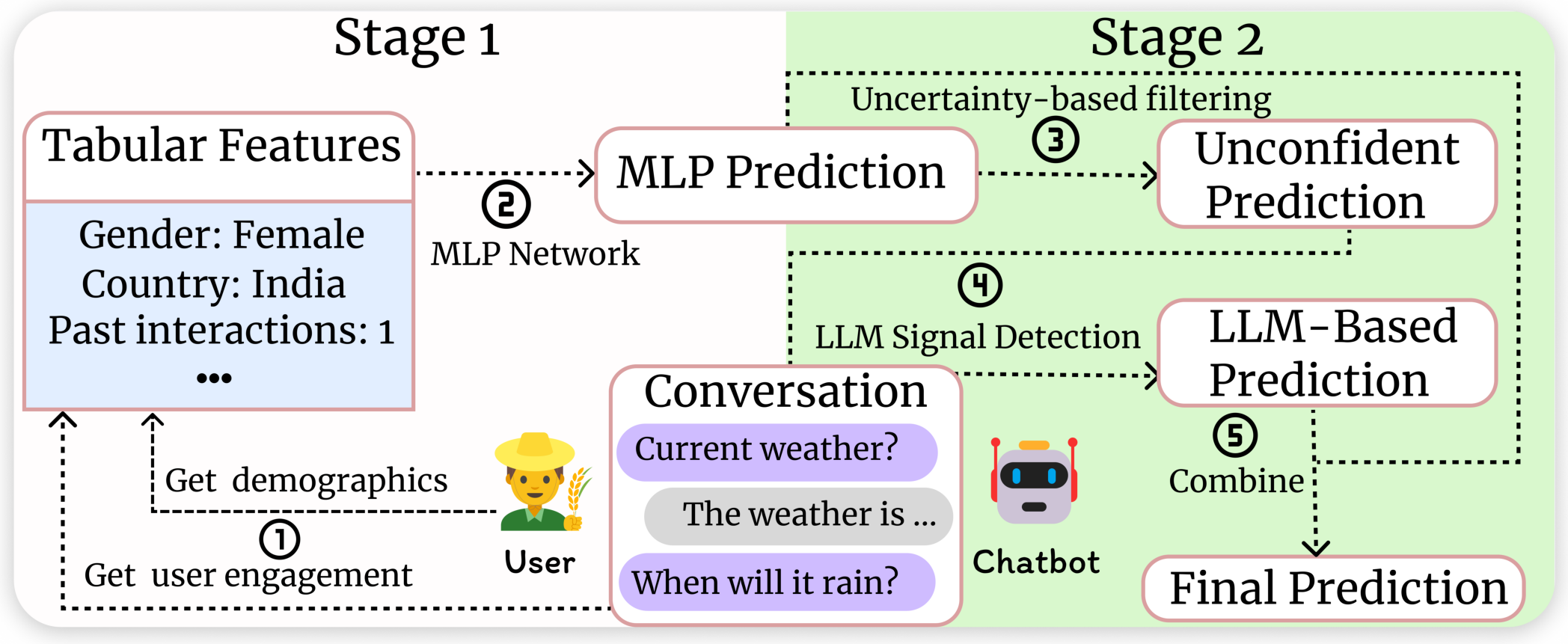}
  \caption{Context-Guided Churn Prediction}
  \label{fig:main_framework}
\end{figure}

\subsubsection{MLP prediction}
In the base model, we predict user churn solely on tabular features. Each instance \((\mathbf{E_{u,d}},\mathbf{D_{u}})\) is passed into a Multilayer Perceptron (MLP) network \(f_\theta\) to outputs logits  \(f_\theta(x_{u,d}) \in \mathbb{R}^2\), which is later converted into class probabilities \(\hat{\mathbf{p}}_{u,d}\) by the softmax function.
The predicted value of the MLP network is
\(
\hat{y}_{u,d}
    = \arg\max_{k \in \{0,1\}} \hat{p}_{u,d}^{(k)},
\)
and the confidence is denoted as
\(
\mathrm{conf}(x_{u,d})
    = \max\{\hat{p}_{u,d}^{(0)},\, \hat{p}_{u,d}^{(1)}\}.
\)
An instance \(x_{u,d}\) is considered unconfident when
\(
\mathrm{conf}(x_{u,d})<= 0.6.
\)
For these unconfident instances, the MLP model that relies on \((\mathbf{E_{u,d}},\mathbf{D_{u}})\) struggles to make confident and accurate predictions. In such cases, we leverage an LLM to extract signals from \(c_{u,d}\) to provide additional predictive power. We set the confidence threshold to 0.6 to balance predictive performance and computational efficiency. We experimented with a range of threshold values from 0.5 to 0.8 and observed that increasing the threshold resulted in fewer instances being forwarded to the downstream LLM, which led to a significant decrease in model performance. In contrast, lowering the threshold caused more instances to be processed by the LLM, but did not yield meaningful performance improvements. Instead, it substantially increased the LLM's computational workload and reduced overall system efficiency. Based on these observations, a threshold of 0.6 provides a practical trade-off between effectiveness and efficiency.

\subsubsection{Returning Users}
The overall churn rate of new and returning users shows a significant distinction. Therefore, we treat new and returning users differently. \(u\) is a returning user on \(d\) when \(\mathrm{Past}^{(d-1)}_{u,d}>0\). For such a user \(u\) , we first concatenate their current and historical conversation as \(C^{\text{all}}_{u,d}=(H_{u,d},C_{u,d})\). Then, we define the LLM instructed score for them as
\[
g_{\phi}^{\text{r-stay}}(c^{\text{all}}_{u,d})
    = \max \Big\{
        g_{\phi}(c^{\text{all}}_{u,d}, \mathcal{T}^{\text{stay}}),\;
        g_{\phi}(c^{\text{all}}_{u,d}, \mathcal{P}^{\text{stay}})
      \Big\}.
\]
For a returning user \(u_r\) , if their recent interactions over a considerable period show no signs of continued engagement, such as interest in meaningful topics, possible future questions, or any positive recognition of the chatbot, we consider \(u_r\) to be churning. Therefore, prediction is represented as

\[
\hat{y}^{\text{LLM}}_{u,d}=
\begin{cases}
    1, & g_{\phi}^{\text{r-stay}}(c^{\text{all}}_{u,d}) = 0, \\
    0, & \text{otherwise}.
\end{cases}
\]

\subsubsection{New Users}
\(u\) is a new user on \(d\) when \(\mathrm{Past}^{(d-1)}_{u,d}=0\). For such a user, the absence of historical records constrains the availability of information, including conversations. Therefore, we must rely more heavily on the limited initial text and use LLM to extract richer signals to make accurate LLM-based predictions.
The LLM instructed scores for stay and churn are respectively represented as
\[
g_{\phi}^{\text{n-stay}}(c_{u,d})
    = \max \Big\{
        g_{\phi}(c_{u,d}, \mathcal{T}^{\text{stay}}),\;
        g_{\phi}(c_{u,d}, \mathcal{P}^{\text{stay}})
      \Big\}
\]
\[
g_{\phi}^{\text{n-churn}}(c_{u,d})
= g_{\phi}(c_{u,d}, \mathcal{P}^{\text{churn}}),
\]
and the LLM-based prediction is represented as
\[
\hat{y}^{\text{LLM}}_{u,d}=
\begin{cases}
    1, & g_{\phi}^{\text{n-stay}}(c_{u,d}) = 0 \;\text{and}\;
         g_{\phi}^{\text{n-churn}}(c_{u,d}) = 1, \\
    0, & g_{\phi}^{\text{n-stay}}(c_{u,d}) = 1, \\
    \hat{y}_{u,d}, & \text{otherwise}.
\end{cases}
\]

\section{Experiment}
\subsection{Metrics and Baselines}
We perform timewise train-test split according to a cut-off date, leading to a 7:3 train-test ratio. We use precision, recall and F1 score as our target performance metrics. We particularly emphasize recall because from \partnerorg{}'s position, false negatives are much more costly than false positives. To ensure statistical reliability, we run each experiment on 10 consecutive random seeds.

We compare our approach against several baselines. \textbf{MLP} makes predictions using only tabular features. \textbf{Vanila GPT} directly applies GPT-4o \cite{openai2024gpt4o} to conversations. \textbf{LLM-Based Hybrid Model} jointly trains an MLP and an LLM. Here, we try two SOTA LLMs: Qwen2.5-7B \cite{qwen2025qwen25technicalreport} and Llama3-8B \cite{dubey2024llama}. \textbf{LLM-Based Rubric} \cite{lin2024interpretable}, \textbf{PRAISE} \cite{kim2025llm}, and  \textbf{ArmoRM} \cite{wang2024interpretable} utilize SOTA LLMs to capture accurate interpretable satisfaction signals, while \textbf{Similar Topic Clustering} provides a lightweight alternative. We include more details
about the baselines in Implementation Details in the supplementary appendix.

\subsection{Results}

\begin{table}[t]
\centering
\small
\begin{tabular}{@{}lccc@{}}
\toprule
\textbf{Method} & \textbf{P (\%)} & \textbf{R (\%)} & \textbf{F1 (\%)} \\
\midrule
MLP            & $\mathbf{75.9 \pm 0.5}$ & $72.9 \pm 1.7$ & $74.3 \pm 0.7$ \\
Vanilla GPT    & $50.3 \pm 0.1$ & $75.8 \pm 0.7$ & $60.5 \pm 0.3$ \\
Pattern Rubric & $64.2 \pm 0.1$ & $64.9 \pm 0.7$ & $64.5 \pm 0.4$ \\
Similar Topic  & $75.7 \pm 0.6$ & $72.9 \pm 1.4$ & $74.3 \pm 0.5$ \\
MLP + Qwen     & $75.8 \pm 1.0$ & $71.4 \pm 4.0$ & $73.5 \pm 1.6$ \\
MLP + Llama    & $75.8 \pm 0.9$ & $72.5 \pm 3.7$ & $74.1 \pm 1.6$ \\
ArmoRM         & $67.1 \pm 1.0$ & $66.7 \pm 5.3$ & $66.8 \pm 2.2$ \\
PRAISE         & $63.1 \pm 0.6$ & $80.4 \pm 1.3$ & $70.7 \pm 0.5$ \\
\midrule
\textbf{\methodname} & $74.4 \pm 0.7$ & $\mathbf{81.3 \pm 1.5}$ & $\mathbf{77.7 \pm 0.4}$ \\
\bottomrule
\end{tabular}
\caption{Performance comparison (mean $\pm$ SD over 10 runs, all values $\times 100$).}
\label{tab:main_table}
\end{table}

We report the experiment results in Table~\ref{tab:main_table}. \methodname{} achieves the best F1 score and recall.
Its advantage on F1 score is statistically significant, by a wide margin, according to Pairwise P-Value in the supplementary appendix. Its advantage in recall is also significant against all baselines but one, PRAISE. Nevertheless, it has a 11.3\% precision advantage compared to PRAISE.
Some key baselines do not perform as well. In particular, LLM pattern rubric yields suboptimal performance, showing a clear difference between satisfaction prediction and churn prediction. Baselines with LLM fine-tuning do not add discernible value to MLP. This is further exacerbated by their compute and maintenance cost which can be prohibitive at organizations like \partnerorg{}.

We designed \methodname{} guided by \partnerorg{}'s priorities that missing potential churning users is far more costly than some false-positive alerts, and hence our emphasis on recall instead of precision.
In fact, farmers in the countries served by \partnerorg{} generally welcome extra farming tips and notifications from \appname{} due to the lack of other means.
\appname{} has seen about 432,000 queries a year. Compared to most baselines, \methodname{} could identify 14,200 more farmers who would have left the platform on an annual basis. Compared to PRAISE which \methodname{} has a small advantage in recall, \methodname{} identifies 2,300 more churners while preventing nearly 50,000 false-positive interventions.
We further diagnose failure modes of SOTA baselines in the following subsection and conduct ablation studies across multiple dimensions in the Ablation Studies section.

\subsection{Failure Mode Analysis}

We further analyze why SOTA LLM-based baselines underperform and find they systematically conflate dialogue quality with user retention. We identify three distinct failure modes (detailed examples appear in Failure Mode Examples in the supplementary appendix):

\paragraph{Task Completion Fallacy} SOTA baselines often predict high retention solely based on high response quality. However, in task-oriented domains, a successful answer often leads to immediate exit. \methodname{} correctly identifies that despite the successful resolution, the user’s sparse interaction history signals a ``one-off'' consultation rather than long-term engagement.

\paragraph{Linguistic Noise Masking} Baselines frequently interpret surface-level disfluencies, such as repeated or poorly phrased questions, as low-quality interactions. \methodname{} looks past this noise to detect urgent needs such as ``disease prevention during rainy season'' drive retention regardless of conversational fluency. This is particularly relevant considering the limited English fluency and digital literacy of the user base of \appname{}.

\paragraph{Process Agnosticism} Agricultural activities are inherently sequential (e.g., Preparation $\rightarrow$ Application $\rightarrow$ Harvest). Baselines treat queries as isolated events, missing these temporal dependencies. In contrast, \methodname{} detects when a user is in the ``preparation phase'' of a microbial culture, correctly predicting a return visit for the subsequent application guidance.

In summary, SOTA LLM-based methods fail because they view the conversation in a vacuum. By fusing behavioral priors and local contexts with LLM-instructed signals, \methodname{} distinguishes between a satisfied user who leaves because they are finished, and a disengaged user who leaves because they are churning.

\section{Ablation Studies}

Having established the overall performance advantage of \methodname{}, we run ablation studies to examine its robustness against variations in problem formulation and algorithmic choices.

\begin{figure*}[t]
  \centering
  \begin{subfigure}[b]{0.24\textwidth}
    \centering
    \includegraphics[width=\textwidth]{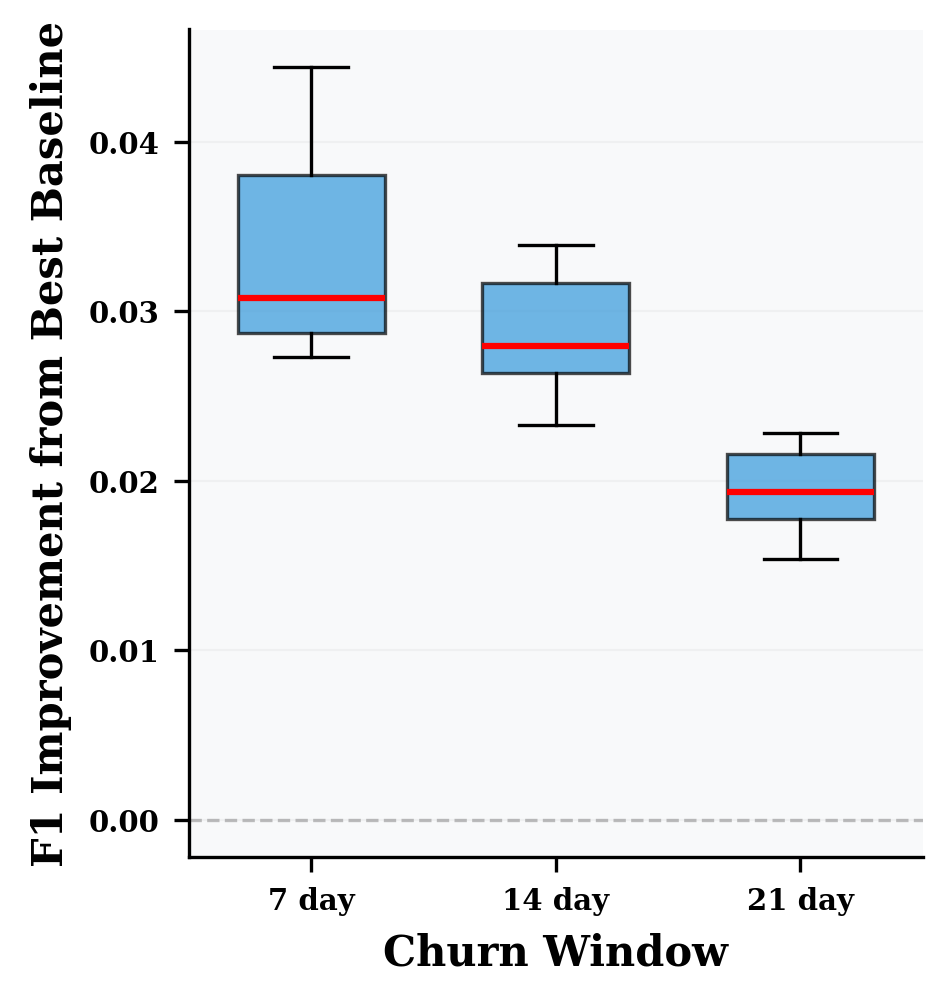}
    \caption{F1 score improvement under different churn windows.}
    \label{fig:return_window}
  \end{subfigure}
  \hfill
  \begin{subfigure}[b]{0.24\textwidth}
    \centering
    \includegraphics[width=\textwidth]{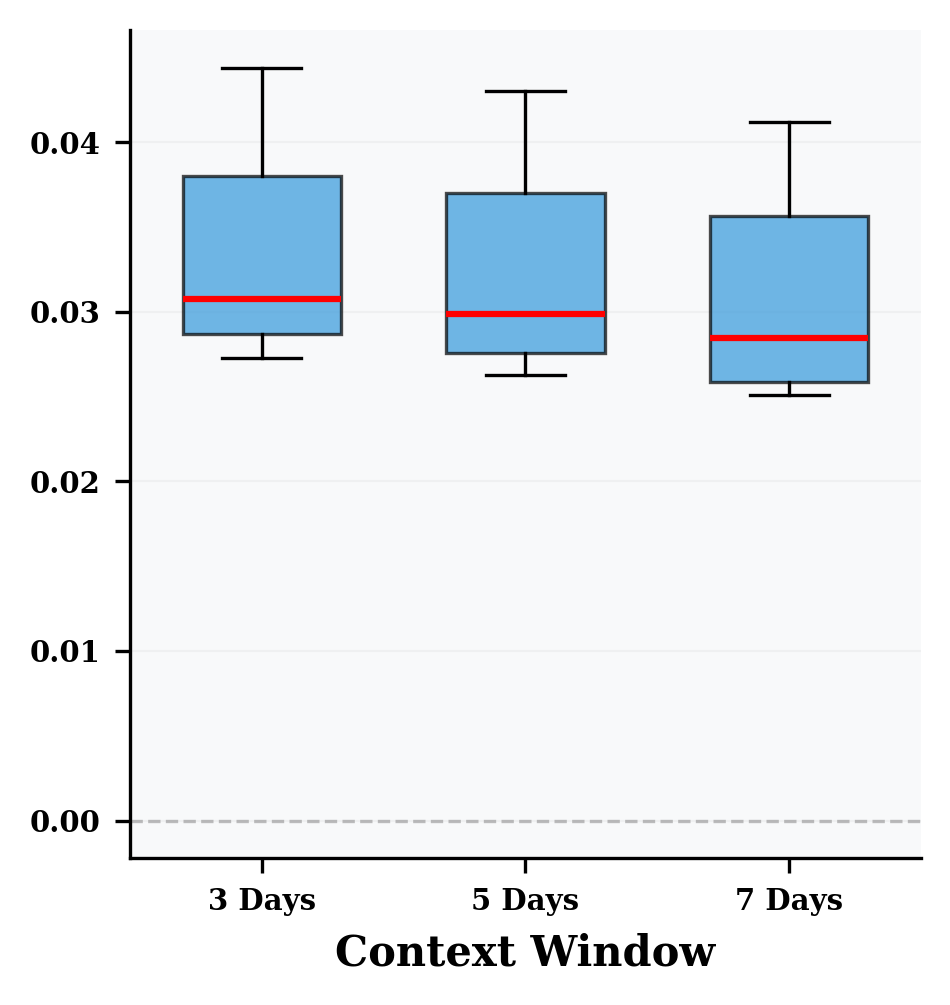}
    \caption{F1 score improvement with different context windows.}
    \label{fig:context_window}
  \end{subfigure}
  \hfill
  \begin{subfigure}[b]{0.24\textwidth}
    \centering
    \includegraphics[width=\textwidth]{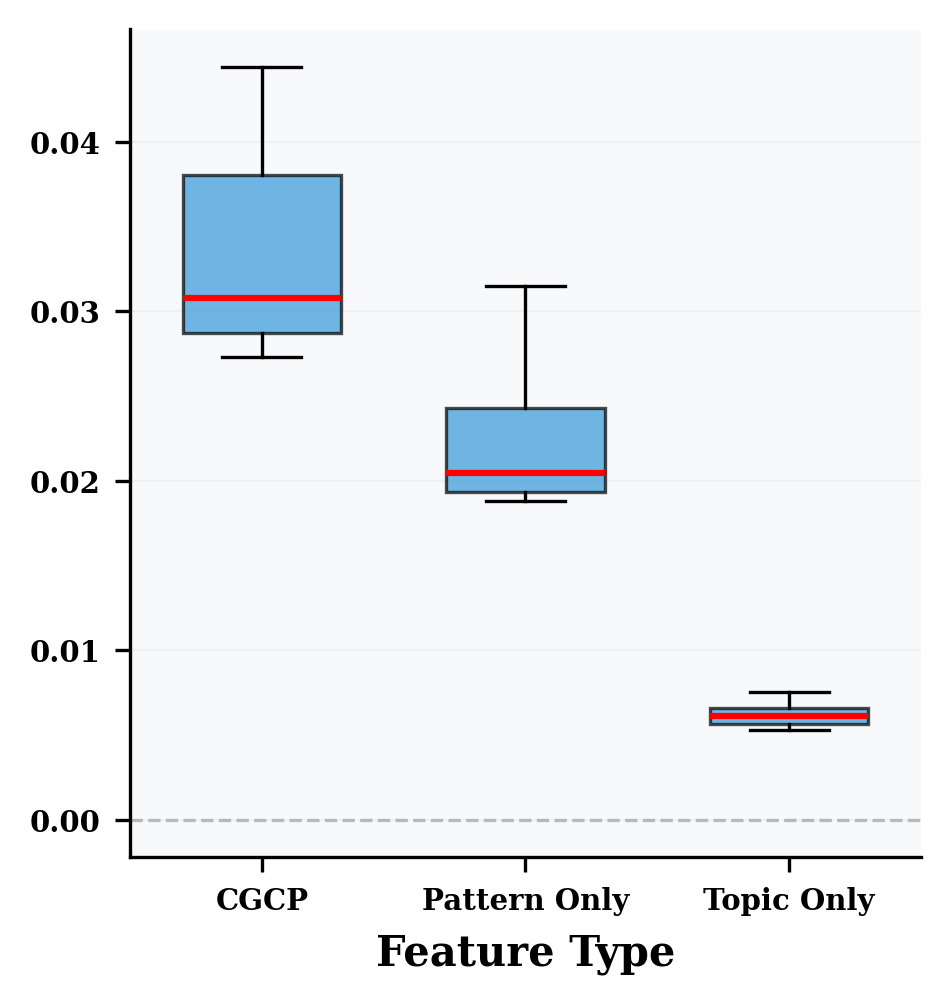}
    \caption{F1 score improvement using only topic or pattern features.}
    \label{fig:feature_type}
  \end{subfigure}
  \hfill
  \begin{subfigure}[b]{0.24\textwidth}
    \centering
    \includegraphics[width=\textwidth]{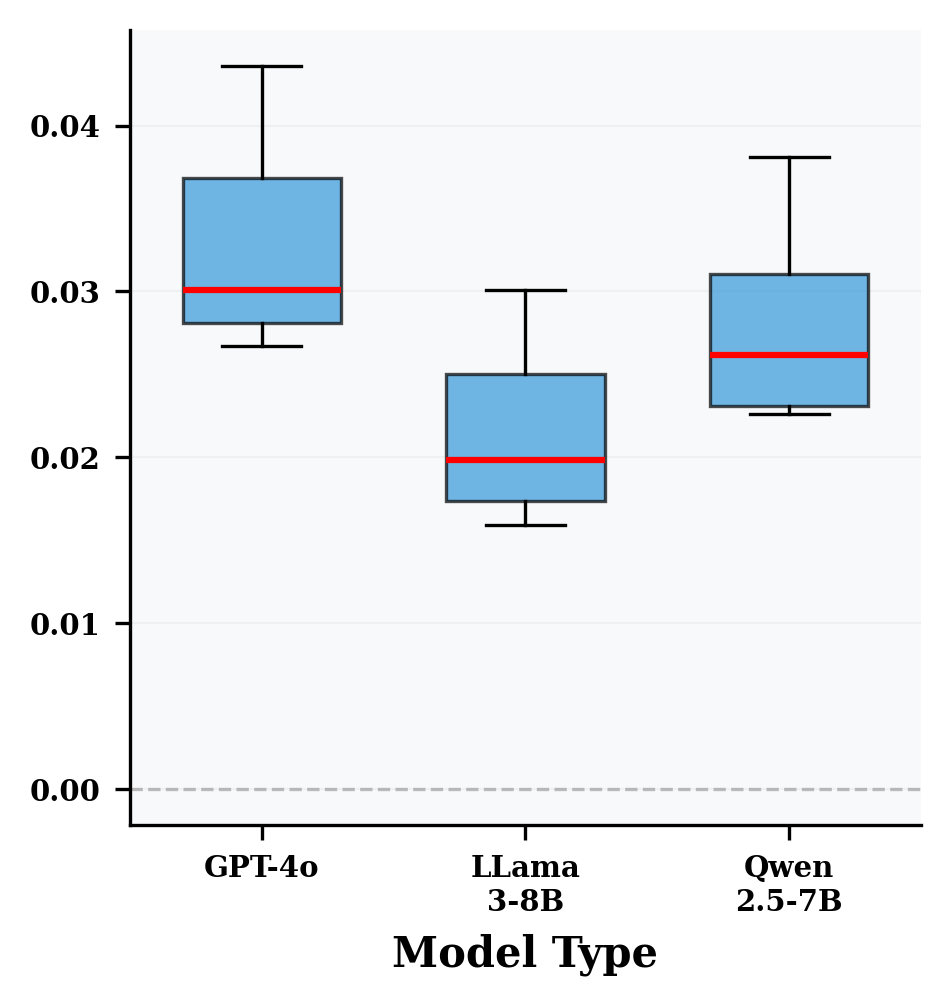}
    \caption{F1 score improvement with open source LLMs.}
    \label{fig:llm_compare}
  \end{subfigure}
  \caption{Ablation study results showing F1 score improvements from the base model across different experimental conditions.}
  \label{fig:ablation_study}
\end{figure*}

\subsection{Churn Window}
We initially set the churn window to 7 days. We now extend this window of prediction to 14 and 21 days. According to Figure~\ref{fig:return_window}, our model has performance edge slightly reduced but can still outperform the best baseline.

\subsection{Context Window}
The context window was initially set to 3 days.
We now experiment with increasing the length of the context window \(c\) to 5 and 7 days. Result in Figure~\ref{fig:context_window} shows that the performance does not change much with longer context windows. However, longer windows would require more computational resources. Also, long context windows may introduce slight confusion since older signals from users who have been inactive for several days can overshadow recent behavior.

\subsection{Patterns-Only and Topic-Only}
We only use pattern features \(\mathcal{P}^{\text{churn}}\) and \(\mathcal{P}^{\text{stay}}\), or topic features \(\mathcal{T}^{\text{churn}}\) and \(\mathcal{T}^{\text{stay}}\), and both returning users and new users are treated equally. Here, we construct \(\mathcal{T}^{\text{churn}}\) to enable topic-only detection. Results in Figure~\ref{fig:feature_type} validate our framework which leverages both pattern and topic features and applies differently for new or returning users. Also, it verifies our decision to exclude \(\mathcal{T}^{\text{churn}}\) which is conceptually unjustified.

\subsection{Open-Source LLMs}
We use GPT-4o to build LLM-based features for \methodname{} in the LLM Feature Generation subsection. We now experiment with using open-source LLMs like Qwen 2.5-7B and Llama3-8B to detect such signals. According to Figure~\ref{fig:llm_compare}, \methodname{}'s performance is still robust when using open-source LLMs. The merit of our method does not crucially depend on frontier models, which is helpful in the long-term, large-scale adoption at organizations like \partnerorg{}.

\section{Pilot Study with Stakeholders}

Since \appname{} operates within government-endorsed extension systems, a full-scale national deployment to all farmers' live data faces higher regulatory hurdles than commercial platforms.
To address this, we ran a pilot study with real stakeholders to evaluate churn predictions in realistic use settings, so that once the regulatory process is complete, the model can be deployed at scale.

\subsection{Explanation Models}
\label{explanation-models}
Effective deployment of AI decision-support requires validation of how stakeholders interact with model outputs~\cite{doshi-velez_towards_2017, liao_human-centered_2022}, and explanations can fail in practice if not evaluated in situ~\cite{wiegreffe_measuring_2022, jacovi_towards_2020}, a gap especially acute in agriculture~\cite{wyche_why_2016}. To ensure that the diverse stakeholders can readily comprehend and analyze churn prediction, it is imperative to design how to communicate the churn prediction results. We developed three methods: MLP-LIME, GPT-Prompting, and \methodname-UserIntent, to explain the churn predictions, with examples shown in Explanation Examples in the supplementary appendix.

\paragraph{MLP-LIME}
MLP-LIME uses a group of tabular features to predict user churn and employs Local Interpretable Model-agnostic Explanations (LIME) \cite{ribeiro_why_2016} to generate local explanations for individual predictions. The top three most influential features in each prediction are recorded and fed into GPT-Prompting (see Prompt: Generate Explanation for MLP-LIME in the supplementary appendix), which outputs human readable explanations.

\paragraph{GPT-Prompting}
We prompt a GPT-4o to determine if the user will churn based on their conversation and, at the same time, provide a short sentence of explanation on the prediction.

\paragraph{\methodname-UserIntent}
Based on \methodname, we first extract return-related topics with a GPT model and then prompt it (see Prompt: Generate Explanation for \methodname-UserIntent in the supplementary appendix) to produce a concise rationale linking these topics to the predicted outcome, thereby supporting signals in users’ needs. 

\subsection{Study Procedure}

We recruited 8 \partnerorg{} staff members familiar with \appname{} workflows and not involved in model development (profiles appear in Participant Demographics in the supplementary appendix); each received \$30 compensation. Each participant was shown outputs and explanations from three models predicting user return likelihood: (1) MLP-LIME, (2) GPT-Prompting, (3) \methodname-UserIntent. The primary outcomes were explainability, actionability, and preference among the model approaches. The study followed a two-part structure: a model output comparison task and a semi-structured interview, approved by our IRB.

Participants took part in an online session (45 minutes) reviewing around 10 anonymized \appname{} user cases each, with randomized model output ordering to avoid bias. Informed by the literature on explanation evaluation~\cite{gilpin2018explaining, coroama2022evaluation, akhtar2023survey, kadir2023evaluation}, participants evaluated each output on three dimensions: \textbf{explainability}, \textbf{actionability}, and \textbf{preferability}. We also assessed prediction \textbf{accuracy} and explanation \textbf{faithfulness} independently of participant input.

Participants then completed a 15-minute semi-structured interview covering overall impressions, reasoning behind preferences, and suggestions for improvement. Audio was recorded with consent.

\subsection{Quantitative Findings}
We quantify model effectiveness in real-world usage using objective accuracy and faithfulness, as well as subjective stakeholder-centered metrics.  % real-world stakeholder-centric metrics
Participant P0 was treated as a pilot study and excluded from the analysis. Participants evaluated different numbers of \appname{} cases due to session time limits: P1 and P7 reviewed 8 cases, P3 reviewed 9 cases, and P2, P4, P5, P6 reviewed 10 cases, resulting in 65 model output comparisons. These results are aggregated in Tables~\ref{tab:faithfulness_scores} and~\ref{combined_evaluation_results}.

\paragraph{Accuracy and Faithfulness}
We first evaluate the prediction accuracy and the explanation faithfulness of these methods on the presented data points, which do not require participant input.
\methodname-UserIntent Model achieves the highest accuracy of \(60\%\), followed by GPT-Prompting at \(50\%\) and MLP-LIME at \(30\%\). As for faithfulness, we examine whether each model's explanation adheres to the actual evidence encoded in \(\mathbf{E_{u,d}}\), \(\mathbf{D_u}\), or \(C_{u,d}\), leveraging LLM-as-a-judge to generate faithfulness score. 
To ensure robustness, we employ
three different models: DeepSeek-V3.2-Exp, claude-sonnet-4-5, and gemini-2.0-flash, to evaluate the outputs. None of these models, nor their siblings from the same companies, were used in any of the three prediction models. 
As shown in Table~\ref{tab:faithfulness_scores}, \methodname-UserIntent consistently achieved the highest faithfulness score among the three methods.
In addition to scoring, we also shuffle the model outputs and ask each evaluator LLM to choose the one output that aligns with the raw data the most. Table~\ref{tab:faithfulness_scores} shows that \methodname-UserIntent still tops the ranking in comparison. 

\begin{table*}[t]
\centering
\begin{tabular}{lccc c}
\toprule
\textbf{Judge} & \textbf{GPT} & \textbf{MLP} & \textbf{CGCP} & \textbf{Preferred} \\
\midrule
Claude-Sonnet
& $0.5\,(0.25)$
& $0.4\,(0.24)$
& $1.0\,(0.00)$
& \methodname \,(5) \\
DeepSeek-V3
& $0.4\,(0.24)$
& $0.5\,(0.25)$
& $0.6\,(0.24)$
& \methodname \,(7) \\
Gemini-2.0
& $0.7\,(0.21)$
& $0.8\,(0.16)$
& $1.0\,(0.00)$
& \methodname \,(6) \\
\bottomrule
\end{tabular}
\caption{Faithfulness scores (with variance in parentheses) evaluated by three LLM judge models. The rightmost column shows the most frequently preferred method with number of times they are chosen in parentheses. \methodname-UserIntent consistently achieved the highest faithfulness score.}
\label{tab:faithfulness_scores}
\end{table*}

\paragraph{Explainability} Explainability measures if participants could correctly infer models' predictions from their explanations. We calculate the proportion of correct inferences for each participant and model and then average them across all participants. GPT-Prompting achieved the highest explainability, followed by \methodname-UserIntent and MLP-LIME. 

\paragraph{Actionability} Actionability captures how often participants felt each model output offered useful insights to improve \appname{}. For each model, we compute the proportion of ``yes'' responses per participant and average the values across the participants. GPT-Prompting achieved the highest actionability (96.8\%), indicating that participants found that it contained the most improvement-oriented insights. \methodname-UserIntent was also viewed as helpful with strong actionability.

\paragraph{Preferability} For preferability, participants chose one explanation as the most helpful among the three models for each data point. \methodname-UserIntent and GPT-Prompting are equally preferred by the participants, outperforming MLP-LIME by a wide margin.

\begin{table}[t]
\centering
\small
\begin{tabularx}{\columnwidth}{@{}lXcc@{}}
\toprule
\textbf{Measure} & \textbf{Model} & \textbf{Mean / Count} & \textbf{SD / \%} \\
\midrule
\multirow{3}{*}{Explainability}
 & MLP-LIME        & 0.515 & 0.198 \\
 & GPT-Prompting   & \textbf{0.971} & \textbf{0.049} \\
 & \methodname-UserIntent & 0.669 & 0.174 \\
\midrule
\multirow{3}{*}{Actionability}
 & MLP-LIME        & 0.577 & 0.268 \\
 & GPT-Prompting   & \textbf{0.968} & \textbf{0.046} \\
 & \methodname-UserIntent & 0.805 & 0.164 \\
\midrule
\multirow{3}{*}{Preferability}
 & MLP-LIME        & 6     & 9.2\% \\
 & GPT-Prompting   & 30    & \textbf{46.2\%} \\
 & \methodname-UserIntent & 29    & 44.6\% \\
\bottomrule
\end{tabularx}
\caption{Explainability, actionability, and preferability of the models evaluated by pilot study participants.}
\label{combined_evaluation_results}
\end{table}

\subsection{Qualitative Findings}
\label{app:qualitative-main}
We used reflexive thematic analysis~\cite{cooper_handbook_2012, braun_reflecting_2019} to examine participants' interpretations from 142 minutes of audio, iteratively coded~\cite{saldana_coding_2009}, arriving at three themes. Additional findings are in Additional Qualitative Findings in the supplementary appendix.

\paragraph{Do stakeholders want explanations in their work to inform actions?} \partnerorg{} staff consistently viewed explanations as essential for guiding concrete next steps: acquisition, engagement, and content strategies. As P5 reflected, \textit{"It gave me an idea, what to improve or to do better, or what are the next steps to take [...] when it comes to acquisition and engagement on \appname{}."}

\paragraph{What do stakeholders prefer in the model output?} Participants strongly preferred explanations revealing \textit{why} a user might return, not just whether they would, finding \methodname-UserIntent outputs informative in ways otherwise unavailable from platform analytics. P6 explained, \textit{"[\methodname-UserIntent] was really providing the information that would otherwise not really be available. [...] It often made more sense to me to really understand the user intent of why they want to come back."}

\paragraph{How might explanations fall short?} As \methodname-UserIntent extracts only a single dominant user interest, it may overlook users active across multiple domains. P6 cautioned, \textit{"They [farmers] might be asking a question on poultry, but they might also be growing some particular crop, so I think the user behavior is more important than whether that query has been resolved in that moment."}

\section{Conclusion and Lessons Learned} 

We presented \methodname, a hybrid framework for agricultural churn prediction. By integrating behavioral priors with LLM-detected intent signals, \methodname{} is projected to retain 14,200 additional farmers or prevent 50,000 false positive alerts annually compared to SOTA baselines.
Our pilot evaluation highlighted that successful deployment hinges not just on accuracy, but on interpretable and actionable explanations. We also learned the following lessons.

\paragraph{Technical Realities \& Design Choices} User inputs are linguistically diverse with non-standard grammar, and limited digital literacy means generic NLP signals fail — motivating our domain-specific LLM features. We prioritize recall over precision because human review acts as a safety layer, making missed churn far costlier than false alarms.

\paragraph{Nuances in Stakeholder Interpretation} Our study revealed a tension between likability and accuracy: stakeholders preferred GPT-Prompting's interpersonal tone even when \methodname{}-UserIntent was factually more faithful. Staff also found ``Return'' predictions intuitive but ``Churn'' predictions speculative, and frequently used the model to understand the farmer's perspective.

\paragraph{Deployment Status \& Impact} Strict governmental compliance within government-endorsed extension systems precluded immediate rollout, motivating our pilot study with domain experts to validate utility before facing end-users. Beyond churn prediction, \methodname{}'s behavioral signals are now informing \partnerorg{}'s broader content strategies, helping tailor agronomic advice even for users not at risk of churning.

\newpage
\section{Acknowledgments}
This work is partially supported by a Google Academic Research Award. We thank \partnerorg{} for the continuous engagement and collaboration, and the study participants for their time and insights.

\bibliography{dg_mdas_v2, software}
\clearpage

\appendix
\setcounter{secnumdepth}{2}

\section{Implementation Details}

\subsection{Response Quality}
\label{app:appendix_response_quality}
In the \appname{} Dataset subsection, we mention the quality of responses, which has little predictive power. A GPT-4o model is employed to grade the question-response pair from a scale of 1 to 5, where 1 refers to poorly addressed and 5 stands for excellent. Finally, the average response quality score is calculated for both churning and staying instances. We found that there is minimal difference in average, leading to the conclusion that response quality is not predictive.

\subsection{MLP Implementation}
\label{app:appendix_MLP}
In the MLP model, we predict user churn solely on tabular features. Each instance \((\mathbf{E_{u,d}},\mathbf{D_{u}})\) is passed into a Multilayer Perceptron (MLP) network \(f_\theta\). Input features are preprocessed through a pipeline that imputes missing values and applies one-hot encoding to categorical variables in \((\mathbf{E_{u,d}},\mathbf{D_{u}})\). The model outputs logits  \(f_\theta(x_{u,d}) \in \mathbb{R}^2\) and converts them into class probabilities \(\hat{\mathbf{p}}_{u,d}\) by the softmax function. In \methodname, the only fine-tuning needed is in the MLP training part where we optimize a three-layer network with hidden dimensions $256 \rightarrow 128 \rightarrow 64$, each equipped with ReLU activations, batch normalization in the first two layers, and dropout ($p=0.5$) for regularization. We train the model using class-weighted cross-entropy loss to address label imbalance, AdamW optimization ($\text{lr}=10^{-3}$, weight decay $=10^{-4}$), and a batch size of 128. 

\subsection{Baselines}
\label{app:appendix_baselines}

\subsubsection{LLM-Based Hybrid Model}
In the LLM-based hybrid model, text features are encoded by a LLM, fine-tuned with LoRA (Low Rank Adaption) \cite{hu2022lora} which efficiently updates only a small subset of parameters in the attention layers. The final hidden state from the LLM serves as the text representation. Simultaneously, tabular features are processed through two pathways. Categorical features are embedded and combined with normalized numerical features, then passed through a multilayer perceptron to produce tabular-specific embeddings. The text embeddings and processed tabular embeddings are concatenated to form a joint representation that balances information between textual and tabular features. Finally, this combined embedding is fed into a linear classification layer, which produces the final churn predictions. We fine-tune Qwen2.5-7B with LoRA for joint text--tabular classification.
We use a maximum input length of 256 tokens, a batch size of 8, a learning
rate of $2\times10^{-4}$. LoRA adapters are applied to the attention projections with rank $r=8$, $\alpha=16$, and dropout 0.1.
Tabular features are processed by a two-layer MLP (128 and 64 hidden units with ReLU and 0.2 dropout).

\subsubsection{LLM-Based Rubric}
From \cite{lin2024interpretable}, a set of well-constructed patterns can predict user satisfaction accurately. Similarly, we build a rubric based on those positive and negative patterns, from which irrelevant ones are removed. When more positive patterns are found, the model will predict return. Otherwise, the model will predict churn.

\subsubsection{Automatically Feature Generation}
First, We extract features based on conversations automatically via a GPT-4o model. We use a prompt to obtain up to one topics from each query in every conversation in the whole dataset. Then, sentence embeddings are created for those generated topics. We detect similar topics by calculating the similarity and merge with a distance threshold at 0.2. With clustered topics, we are able to identify the top topics most strongly associated with user return. Those topics serve as signals indicating user returning when the base model is unconfident. When any of the topics is detected, the model predicts user as return, else churn. Finally, we calculate the distance of each topic in the conversation from signal topics. A match occurs when two topics are similar, with similarity above 0.8. 

\subsubsection{ArmoRM}
We feed conversations between users and the chatbot into a pre-trained RLHFlow/ArmoRM-Llama3-8B-v0.1 \cite{wang2024interpretable} model as input, and output a sequence of human-readable scores including helpsteer-helpfulness, helpsteer-correctness and ultrafeedback-truthfulness. These scores are used as features in a downstream neural network to predict whether a user will return.

\subsubsection{PRAISE}
PRAISE \cite{kim2025llm} estimates USE by generating interpretable natural-language strategies with an LLM, measuring their relevance to user utterances via embedding-based retrieval, and aggregating these relevance scores using a lightweight classifier to produce satisfaction scores. In our work we adapt its prompting and training from user satisfaction estimation to predict user return

\subsection{Prompt: Detecting signals with an LLM}
\label{app:prompt_signal}
\begin{lstlisting}[style=promptstyle]
topic = "Rain prediction timing"

prompt = (
    f"Analyze this conversation and determine if the topic is '{topic}'."
    "Instructions:\n"
    "- Return ONLY '1' if the topic is in the conversation."
    "- Return ONLY '0' if the topic is not in the conversation."
    "- A topic is in the conversation only when its key term and subject is discussed."
    "- Base your decision strictly on the conversation content."
    "- Do not provide any explanation, just the number."
    "Examples:"
    "Example Topic: 'Disease prevention in potatoes'"
    "POSITIVE Example (return 1):"
    "'How can I prevent blight in my potato crops?'"
    "Classification: 1"
    "NEGATIVE Example (return 0):"
    "'What diseases affect potatoes?'"
    "Classification: 0"
    "Now analyze this conversation for the topic '{topic}':"
    "<CONVERSATION>\n{conversation}\n</CONVERSATION>"
    "Classification (1 or 0):"
)
\end{lstlisting}

We try two variations of the prompt used in our study, one that removes the definition of topic, another that removes the illustrative examples from the prompt. We randomly sample 50 data points and manually annotated them to evaluate the performance of each prompt variant in detecting the topic "rain prediction timing". According to Table~\ref{tab:prompt_type}, different prompt designs yield similar performance in this topic detection task. This shows that our LLM features are robust to prompt variations. 

\begingroup
\centering
\small
\begin{tabular}{lc}
\toprule
\textbf{Prompt Type} & \textbf{Accuracy} \\
\midrule
Standard Prompt       & 0.98 \\
No-Example Prompt     & 0.96 \\
No-Definition Prompt  & 0.96 \\
\bottomrule
\end{tabular}
\captionof{table}{Accuracy under different prompt variants.}
\label{tab:prompt_type}
\par
\endgroup

\subsection{Prompt: Generate Explanation for \methodname-UserIntent}
\label{app:prompt_intent}
\begin{lstlisting}[style=promptstyle]
prompt = (
    "You are an agricultural expert explaining why users will or will not return to an agriculture chatbot."
    "Be concise and connect ONLY to the specific agricultural topics listed."
    "Instructions:"
    "- Return 2 to 3 short phrases."
    "- Each phrase up to 5 words."
    "- Phrases separated by commas."
    "- Must follow logical sequence: what  why  action."
    "- Must directly relate to the EXACT topics listed."
    "- No quotation marks."
    "- End with a period."
    "- Output ONLY the reason phrases, nothing else."
    "Examples:"
    "- Weather constantly evolving, needs frequent updates, user returns regularly."
    "- Initial treatments often fail, requires alternative solutions, return for adjustments."
    "Now generate the reasons for user return based on the following agricultural topics:"
    "<TOPICS>\n{topics_list}\n</TOPICS>"
    "Output:"
)

\end{lstlisting}

\subsection{Prompt: Generate Explanation for MLP-LIME}
\label{app:prompt_lime}
\begin{lstlisting}[style=promptstyle]
prompt = (
    "You are analyzing user behavior patterns to determine whether the user will return to a chatbot."
    "Instructions:"
    "- Output two lines only:"
    "    Prediction: {prediction}"
    "    Reason: [Reason 1], [Reason 2], and [Reason 3]"
    "- The Reason line must be a single sentence."
    "- Each reason phrase must be 2 to 5 words."
    "- Use the feature descriptions EXACTLY as provided in the evidence."
    "- Connect phrases with commas."
    "- No added interpretation, no rephrasing, no extra commentary."
    "- Total length of the Reason line must stay under 20 words."
    "Examples:"
    " ... "
    "Prediction: Return"
    "Reason: Low daily time usage, has past interaction, and low recent interaction"
    "Now use ONLY the evidence below to generate the Prediction and Reason:"
    "<EVIDENCE>\n{features_text}\n</EVIDENCE>"
    "Output:"
)


\end{lstlisting}

\section{Failure Mode Examples}

\begin{table}[!ht]
\centering
\small
\begin{tabularx}{\columnwidth}{@{}>{\raggedright\arraybackslash}p{0.95in}X@{}}
\toprule
\multicolumn{2}{@{}l@{}}{\textbf{Task Completion Fallacy}} \\
\midrule
\textbf{Raw Conversation} &
User Status: \textbf{Churn} \newline
\textbf{Q:} What is SRI?
\textbf{A:} Hello [username]! SRI, or the System of Rice Intensification, is an innovative farming practice \dots \newline
\textbf{Q:} What is the present weather?
\textbf{A:} 3-Day Weather Forecast \dots Happy farming! \\
\textbf{\methodname} &
\textbf{Active history:}
2024--10--16,
2024--10--27,
2024--12--09 \newline
\textbf{Explanation:}
There is a long gap between each interaction, thus the user will \textbf{Churn} \\
\textbf{Baselines} &
\textbf{helpsteer.helpfulness}:
0.71 \newline
\textbf{helpsteer.coherent}:
0.76 \newline
\textbf{ArmoRM:}
The response is helpful and coherent, thus the user will \textbf{Return} \\
\bottomrule
\end{tabularx}
\caption{Comparison of learned explanation across different models.}
\label{tab:compare_signals}
\end{table}

\begin{table}[!ht]
\ContinuedFloat
\centering
\small
\begin{tabularx}{\columnwidth}{@{}>{\raggedright\arraybackslash}p{0.95in}X@{}}
\toprule
\multicolumn{2}{@{}l@{}}{\textbf{Linguistic Noise Masking}} \\
\midrule
\textbf{Raw Conversation} &
User Status: \textbf{Return} \newline
\textbf{Q:} How can I keep my cow safe from diseases during the rainy season?
\textbf{A:} To keep cow safe \dots \newline
\textbf{Q:} What is the current weather?
\textbf{A:} 3-Day Weather Forecast \dots \newline
\textbf{Q:} What will the weather be like in the coming days?
\textbf{A:} 3-Day Weather Forecast \dots \\
\textbf{\methodname} &
\textbf{Explanation:}
The user is interested in \textbf{disease prevention} during rainy season, indicating an ongoing health concern that is likely to require continued guidance, thus they will \textbf{Return} to seek further clarification \\
\textbf{Baselines} &
\textbf{User repeat question}:
0.74 \newline
\textbf{PRAISE:}
The user repeats the same question, thus they will \textbf{Churn} \\
\bottomrule
\end{tabularx}
\caption{Comparison of learned explanation across different models (continued).}
\end{table}

\begin{table}[!ht]
\ContinuedFloat
\centering
\small
\begin{tabularx}{\columnwidth}{@{}>{\raggedright\arraybackslash}p{0.95in}X@{}}
\toprule
\multicolumn{2}{@{}l@{}}{\textbf{Process Agnosticism}} \\
\midrule
\textbf{Raw Conversation} &
User Status: \textbf{Return} \newline
\textbf{Q:} Preparation method of liquid Jeevamrutham?
\textbf{A:} You can prepare liquid Jeevamrutha in the following way: \dots \newline
\textbf{Q:} Loan creation
\textbf{A:} Hello C. Parvati! You can \dots \\
\textbf{\methodname} &
\textbf{Explanation:}
The user is interested in the \textbf{preparation of microbial culture}, suggesting a preparation phase that could lead to subsequent application, thus they will \textbf{Return} \\
\textbf{Baselines} &
\textbf{User end conversation with negative sentiment}:
0.69 \newline
\textbf{PRAISE:}
The user shows clear dissatisfaction, they will \textbf{Churn} \\
\bottomrule
\end{tabularx}
\caption{Comparison of learned explanation across different models (continued).}
\end{table}

\section{Additional Qualitative Findings}
\label{app:qualitative}

\paragraph{Theme 1 (continued).} \textit{Explanations validate staff intuition and provide reassurance.} The models' reasoning aligned with staff field experiences of how farmers behave, illustrating reassuring patterns they could already sense but could not verify. P3 noted, \textit{"I'm able to know, this user will come back because of ABCD, [...] because of all those reasons you were listing there. I can continue building the app in the same line, knowing that this is a person who will be coming back to the app because of the 1, 2, 3 things that I got right."}

\paragraph{Theme 2 (continued).} \textit{Specificity can improve usefulness.} Participants valued clear contextual cues about user behavior (e.g., seasonality, repeated queries, cross-domain interests) and preferred the bullet-point structure in GPT-Prompting explanations. P6 said, \textit{"The [GPT-Prompting method] was in several cases very pointed, and something I could resonate with just bullet points."}

\textit{Step-by-step reasoning is helpful.} Several participants valued the logical flow in \methodname-UserIntent outputs for articulating connections between users' questions and return. As P4 put it, \textit{"It gives me what I need step-by-step. Even though it has given me a solution that may not require me to come back, it would make me come back maybe for something else different than what I had asked earlier on."}

\paragraph{Theme 3 (continued).} \textit{Vague or generic explanations are insufficient.} MLP-LIME outputs were frequently viewed as vague, relying on unclear terms like \textit{``low daily usage''} or \textit{``high recent interaction''}. P5 mentioned, \textit{"It felt like it [MLP-LIME] was too generic for us to make any decisions. I simply don't know why the low interaction, what's the time, what's the seasonality, and [...] what is high daily usage? Because it might differ from time to time, season to season."}

\FloatBarrier
\section{Supplementary Tables and Figures}

\subsection{Country-wise Results}

Table~\ref{tab:country_results} reports Precision, Recall, and F1 for MLP and \methodname{} broken down by the three largest countries in the dataset.
\methodname{} improves recall consistently across all countries, with the largest gains in India and Nigeria.
Kenya shows lower overall performance for both models, likely reflecting different programmatic nature.

\begin{table}[!ht]
\centering
\small
\begin{tabular}{@{}llccc@{}}
\toprule
\textbf{Country} & \textbf{Method} & \textbf{P} & \textbf{R} & \textbf{F1} \\
\midrule
\multirow{2}{*}{India}
 & MLP           & 0.75 & 0.82 & 0.78 \\
 & \methodname{} & 0.75 & \textbf{0.87} & \textbf{0.81} \\
\midrule
\multirow{2}{*}{Kenya}
 & MLP           & 0.75 & 0.45 & 0.56 \\
 & \methodname{} & 0.73 & \textbf{0.57} & \textbf{0.64} \\
\midrule
\multirow{2}{*}{Nigeria}
 & MLP           & \textbf{0.85} & 0.77 & 0.81 \\
 & \methodname{} & 0.84 & \textbf{0.83} & \textbf{0.83} \\
\bottomrule
\end{tabular}
\caption{Country-wise Precision (P), Recall (R), and F1 for MLP and \methodname{}. Bold marks the better value per metric per country.}
\label{tab:country_results}
\end{table}

\subsection{\appname{} Dataset}
\begin{figure}[!ht]
  \centering
  \begin{subfigure}[t]{0.48\columnwidth}
    \centering
    \includegraphics[width=\textwidth]{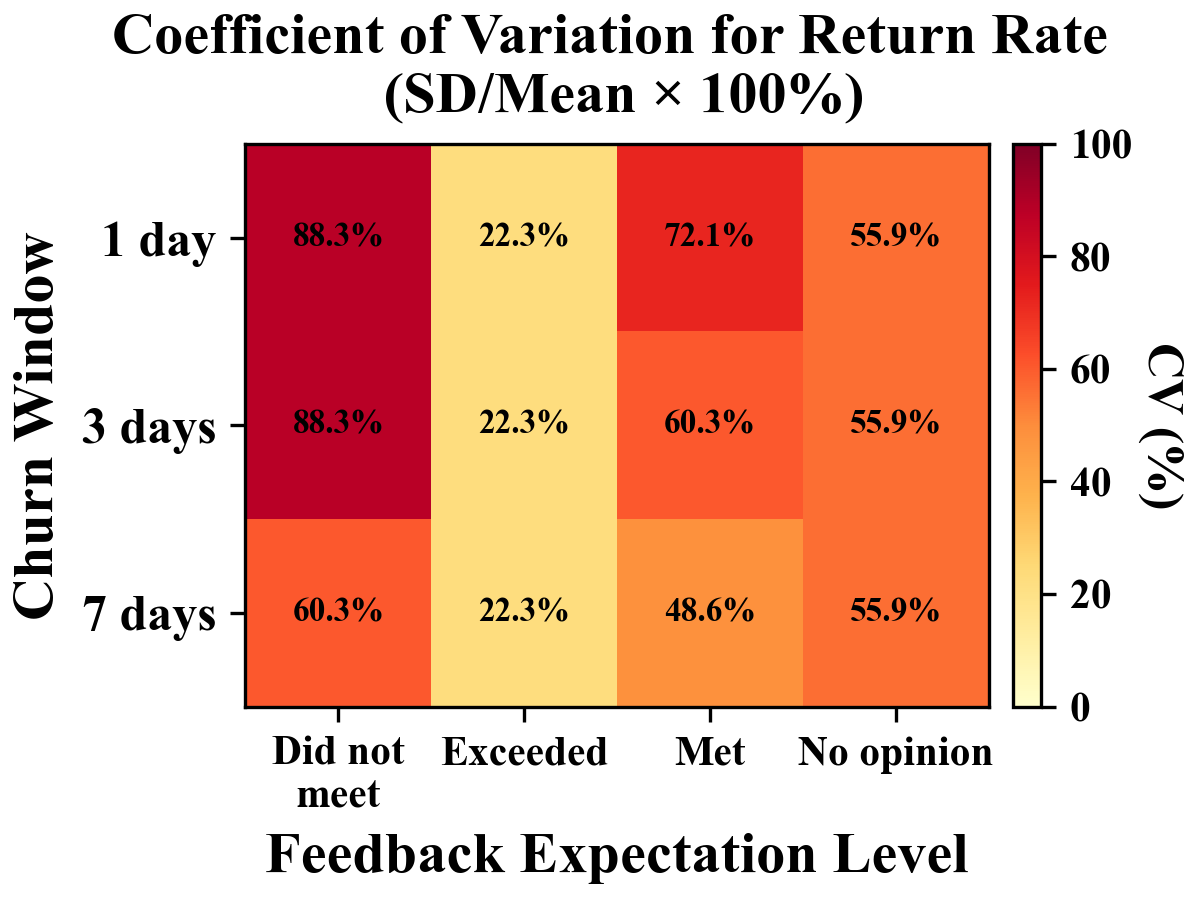}
    \caption{Relationship between user feedback and return rate.}
    \label{fig:user_feedback}
  \end{subfigure}
  \hfill
  \begin{subfigure}[t]{0.48\columnwidth}
    \centering
    \includegraphics[width=\textwidth]{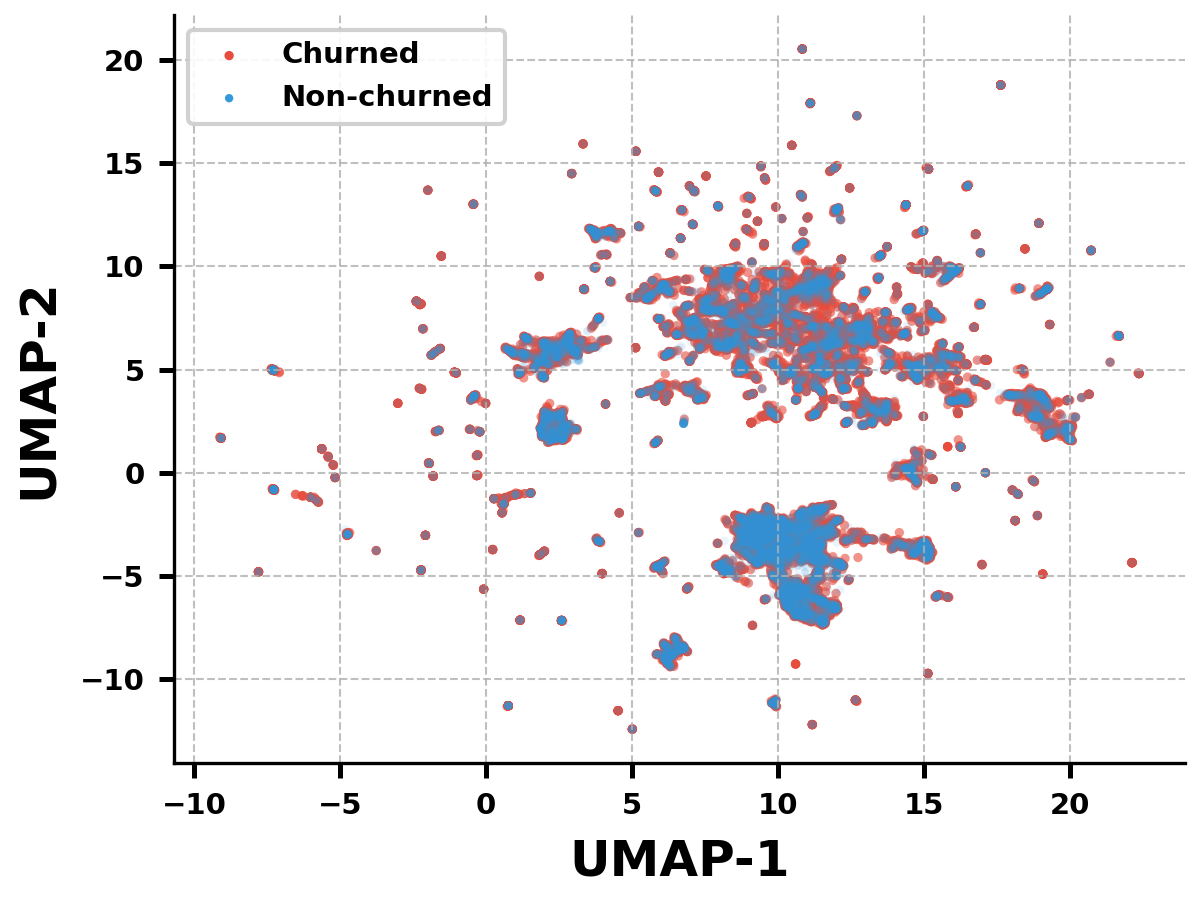}
    \caption{Differences in embedding space for churn and non-churn text.}
    \label{fig:embedding}
  \end{subfigure}
  \par\smallskip
  \begin{subfigure}[t]{0.48\columnwidth}
    \centering
    \includegraphics[width=\textwidth]{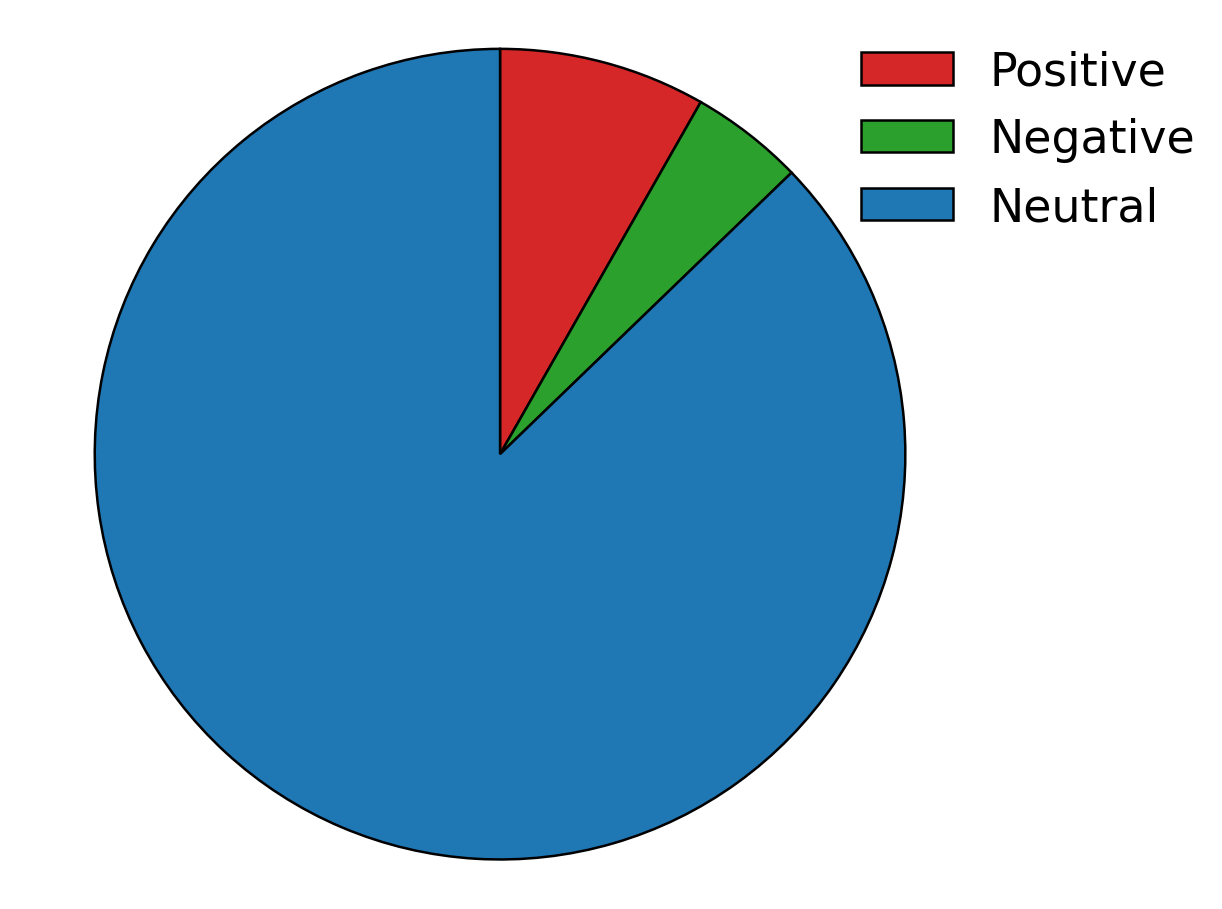}
    \caption{Sentiment distribution of conversations.}
    \label{fig:sentiment}
  \end{subfigure}
  \hfill
  \begin{subfigure}[t]{0.48\columnwidth}
    \centering
    \includegraphics[width=\textwidth]{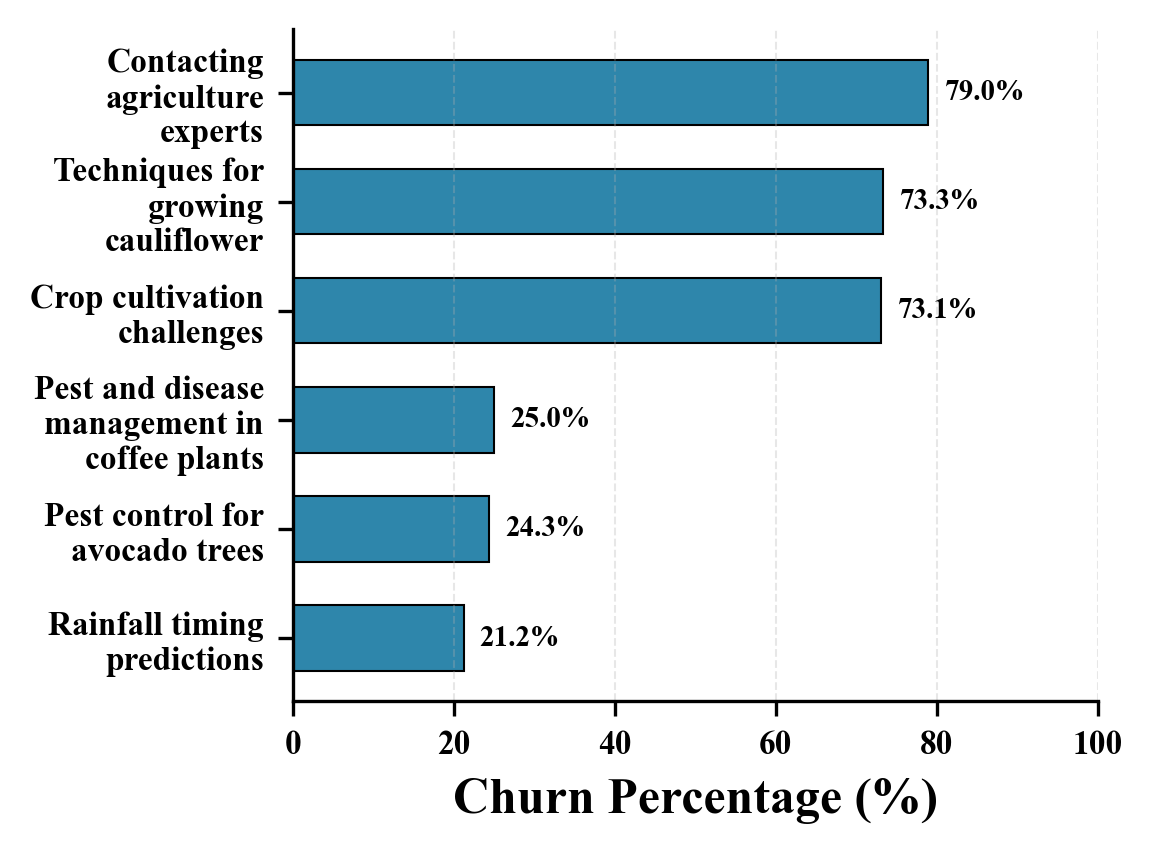}
    \caption{Topics related to churn and non-churn in conversations.}
    \label{fig:topics}
  \end{subfigure}
  \caption{Visualization of Dataset Analysis.}
  \label{fig:dataset_analysis}
\end{figure}

The dataset contains 140562 question-answer pairs between the user and the chatbot, of which 66,401 are from India, 62,438 from Kenya, 9,186 from Nigeria, 1,546 from Ethiopia, and 991 from other countries. More analysis of the dataset is shown in Figure~\ref{fig:dataset_analysis}.

\begin{table}[!ht]
    \centering
    \begin{tabular}{lr}
        \toprule
        \textbf{Country} & \textbf{Number of QA Pairs} \\
        \midrule
        India & 66,401 \\
        Kenya & 62,438 \\
        Nigeria & 9,186 \\
        Ethiopia & 1,546 \\
        Others & 991 \\
        \midrule
        \textbf{Total} & \textbf{140,562} \\
        \bottomrule
    \end{tabular}
        \caption{Dataset distribution by country.}
        \label{tab:dataset_breakdown}

\end{table}

\FloatBarrier
\subsection{Pairwise P-Value}
To evaluate whether our model significantly outperforms each baseline, we compute pairwise p-values using Welch’s t-test on F1 scores.

\begin{table}[!ht]
\centering
\begin{tabular}{l c}
\toprule
\textbf{Baseline Method} & \textbf{p-value} \\
\midrule
MLP                 & $2.21 \times 10^{-9}$ \\
Vanilla GPT         & $2.68 \times 10^{-16}$ \\
Pattern Rubric      & $3.03 \times 10^{-24}$ \\
Similar Topic       & $3.08 \times 10^{-11}$ \\
MLP + Qwen          & $1.36 \times 10^{-5}$ \\
MLP + Llama         & $5.59 \times 10^{-5}$ \\
ArmoRM              & $7.30 \times 10^{-9}$ \\
PRAISE              & $4.71 \times 10^{-20}$ \\
\bottomrule
\end{tabular}
\caption{Pairwise p-values comparing CGCP against each baseline.}
\label{tab:pairwise_p}
\end{table}

\subsection{LLM-Instructed Features}
\begingroup
\centering
\includegraphics[width=0.48\columnwidth,viewport=0 133.68 80.16 267.36,clip]{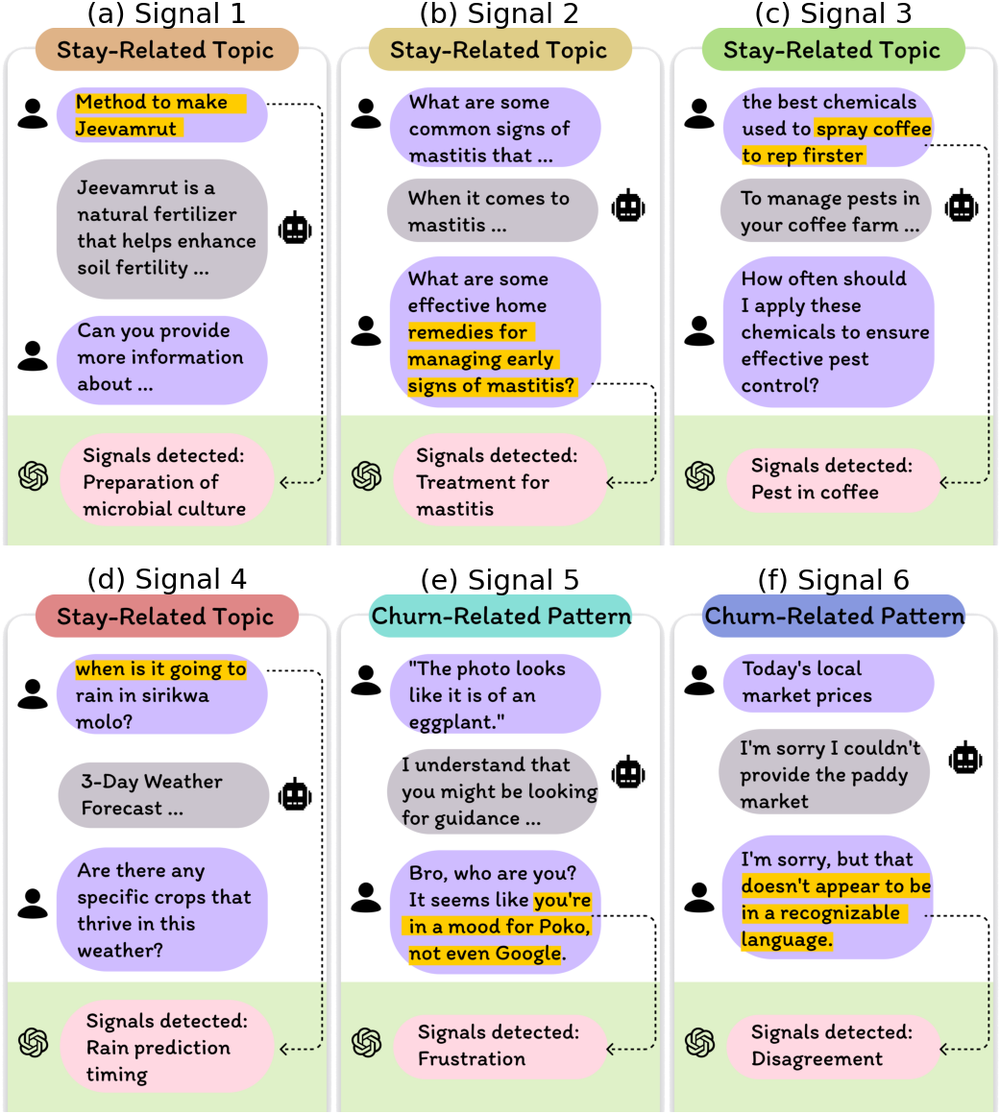}
\hfill
\includegraphics[width=0.48\columnwidth,viewport=80.16 133.68 159.84 267.36,clip]{figures/Modified_Combined_Feature_Presentation.png}
\par\smallskip
\includegraphics[width=0.48\columnwidth,viewport=159.84 133.68 240 267.36,clip]{figures/Modified_Combined_Feature_Presentation.png}
\hfill
\includegraphics[width=0.48\columnwidth,viewport=0 0 80.16 133.68,clip]{figures/Modified_Combined_Feature_Presentation.png}
\par\smallskip
\includegraphics[width=0.48\columnwidth,viewport=80.16 0 159.84 133.68,clip]{figures/Modified_Combined_Feature_Presentation.png}
\hfill
\includegraphics[width=0.48\columnwidth,viewport=159.84 0 240 133.68,clip]{figures/Modified_Combined_Feature_Presentation.png}
\captionof{figure}{LLM-Instructed feature examples.}
\label{fig:feature_presentation}
\par
\endgroup

\subsection{Explanation Examples}

We developed three methods: MLP-LIME, GPT-Prompting, and \methodname-UserIntent, to explain the churn predictions. Table~\ref{tab:data_point_explanations} shows an example of the explanations generated by each method for a specific user query and chatbot response.

\begingroup
\centering
\small
\begin{tabularx}{\columnwidth}{@{}>{\raggedright\arraybackslash}p{1.15in}X@{}}
\toprule
\multicolumn{2}{@{}l@{}}{\textbf{User Query \& \appname{} Response}} \\
\midrule
\multicolumn{2}{@{}>{\raggedright\arraybackslash}p{\columnwidth}@{}}{
\textit{[User]:} Has the cauliflower caught a disease?
Use \appname{} for assistance. \newline\newline
\textit{[\appname{}]:} Aphids, caterpillars, and diamond moths prefer to hide in your plants.
Check your plants weekly—take a photo today and ask questions on \appname{} to receive recommendations on eliminating pests and diseases.
} \\
\midrule
\textbf{Model} & \textbf{Explanation} \\
\midrule
\textbf{MLP-LIME} &
Will return because of:
\textbullet\ High past message count  \textbullet\ Low recent interaction  \textbullet\ Daily time usage
\\
\textbf{GPT-Prompting} &
Will return because of:
\textbullet\ High engagement level  \textbullet\ Seeking advice  \textbullet\ Encouraged further interaction
\\
\textbf{\methodname-UserIntent} &
Will return:
\textbullet\ User Interest: \appname{}  \textbullet\ Reason: Exploring platform capabilities $\rightarrow$ Discovering additional features $\rightarrow$ User returns for guidance
\\
\bottomrule
\end{tabularx}
\captionof{table}{Model explanation example for user return prediction on a \appname{} data-point.}
\label{tab:data_point_explanations}
\par
\endgroup

\subsection{Participant Demographics}
We recruited 8 \partnerorg{} staff members through organizational contacts, facilitated by an ongoing collaboration. All participants are familiar with the \appname{} platform and the user engagement workflows. They were not involved in developing the predictive models or explanation methods, minimizing bias in their evaluations. Each participant received \$30 compensation.
\FloatBarrier
\par
\begingroup
\centering
\begin{tabular}{lll}
\hline
\textbf{Participant ID} & \textbf{Role} & \textbf{Work Location} \\
\hline
P0  & Field Coordinator & Nigeria\\
P1  & Field Coordinator & Kenya \\
P2  & Field Coordinator & Kenya \\
P3  & Field Coordinator & Kenya \\
P4  & Field Coordinator & Kenya \\
P5  & Program Lead & Kenya \\
P6  & User Experience & India/Global \\
P7  & Program Manager & Ethiopia \\
\hline
\end{tabular}
\captionof{table}{Participant demographics.}
\label{tab:participants}
\par
\endgroup

\end{document}